\documentclass[letterpaper]{article} % DO NOT CHANGE THIS
\usepackage{aaai2027}  % DO NOT CHANGE THIS
\usepackage[hyphens]{url}  % DO NOT CHANGE THIS
\usepackage{graphicx} % DO NOT CHANGE THIS
\usepackage{natbib}  % DO NOT CHANGE THIS AND DO NOT ADD ANY OPTIONS TO IT
\usepackage{caption} % DO NOT CHANGE THIS AND DO NOT ADD ANY OPTIONS TO IT
\usepackage{algorithm}
\usepackage{algorithmic}

\usepackage{newfloat}
\usepackage{listings}
\DeclareCaptionStyle{ruled}{labelfont=normalfont,labelsep=colon,strut=off} % DO NOT CHANGE THIS
\floatstyle{ruled}
\newfloat{listing}{tb}{lst}{}
\floatname{listing}{Listing}

\usepackage{booktabs}

\usepackage{amsfonts}
\usepackage{enumitem}
\usepackage{amsmath}

\title{Closing the Loop: Training-Aware Active Preference Querying \\ for Offline Preference-Based RL}

\author{
    Lirong Zhou\equalcontrib,
    Qin-Wen Luo\equalcontrib,
    Yi-Chen Chen,
    Sheng-Jun Huang\corresponding
}

\affiliations{
    Nanjing University of Aeronautics and Astronautics\\
    \{lrzhou,luoqw8,yc.chen,huangsj\}@nuaa.edu.cn
}

\begin{document}

\maketitle

\begin{abstract}
Offline preference-based reinforcement learning (PbRL) learns reward functions from offline datasets and limited preference annotations, avoiding manual reward design and additional environment interaction. 
Existing offline PbRL methods typically decouple preference querying from policy optimization, focusing on reward modeling and offline policy learning given a fixed preference dataset. However, the coverage of the preference set fundamentally constrains the attainable policy performance, while a static set may fail to match the evolving supervision needs of the learned policy. To address these two challenges, we introduce an active learning perspective that formulates offline PbRL as a closed-loop learning process and propose \emph{Training-Aware Active Preference Querying} (APQ). APQ distributes a fixed query budget across multiple rounds, allowing preference querying to adapt to the changing needs of policy training. At each round, APQ selects preference comparisons by jointly considering \emph{Preference Coverage} and \emph{Behavior--Support Mismatch}. Preference Coverage promotes representative supervision in undercovered regions of the offline dataset, whereas Behavior--Support Mismatch provides informative comparisons for regions where actions favored by the current policy receive insufficient support from the behavior data.
A controlled GridWorld study demonstrates the complementary effects of the two criteria. Experiments on D4RL and Meta-World show that APQ improves query efficiency and downstream policy performance over existing offline PbRL methods.
\end{abstract}

% Uncomment the following to link to your code, datasets, an extended version or similar.
% You must keep this block between (not within) the abstract and the main body of the paper.
% Make sure that you do not de-anonymize yourself with these links.
% \begin{links}
%     \link{Code}{https://aaai.org/example/code}
%     \link{Datasets}{https://aaai.org/example/datasets}
%     \link{Extended version}{https://aaai.org/example/extended-version}
% \end{links}

\begin{figure*}[!t]
    \centering
    \includegraphics[width=\textwidth]{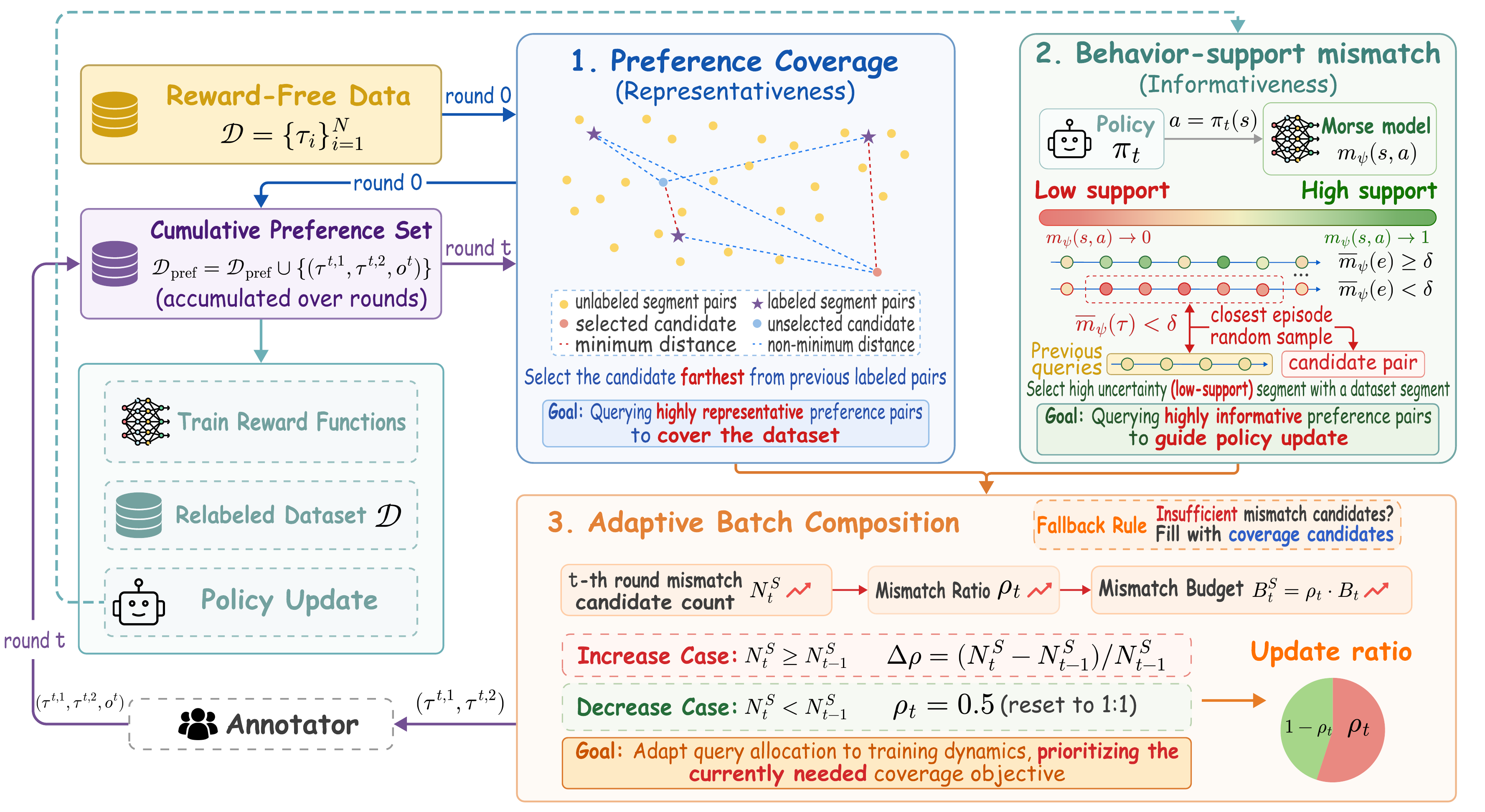}
    \caption{APQ starts with Preference Coverage (PC), then adaptively combines PC and Behavior-Support Mismatch (BSM).
New preferences refine the reward model and guide policy updates, which inform subsequent queries.}
    \label{fig:overview}
\end{figure*}

\section{Introduction}

Reinforcement learning (RL)
\citep{pmlr-v80-haarnoja18b,DBLP:journals/corr/SchulmanWDRK17,
kumar2020conservative,pmlr-v80-fujimoto18a}
relies on reward functions that faithfully encode task objectives. However, in domains such as robotic control \citep{singh2022reinforcement} and healthcare \citep{tang2022leveraging}, desirable behavior is often difficult to express through dense feedback \citep{yang2021believe}, while hand-crafted rewards are costly and prone to misspecification \citep{amodei2016concrete}. Preference-based reinforcement learning (PbRL) instead infers task objectives from pairwise comparisons over behavior segments \citep{christiano2017deep,park2022surf,lee2021pebble,lee2021b,akrour2012april,ibarz2018reward}. Offline PbRL further operates on a fixed dataset, avoiding additional environment interaction and manual reward design \citep{shin2023benchmarks,yang2026opride,shin2021offline,an2023dppo}.

Existing offline PbRL methods primarily improve reward modeling \citep{kim2023preference,choi2024listwise} or enhance the reliability of policy learning \citep{flow2better,inverse} given a fixed preference set, while paying limited attention to how preference pairs are selected \citep{shin2023benchmarks,yang2026opride}. However, preference annotations constitute the sole source of reward-related supervision, thereby directly shaping the learned reward function and constraining policy performance. Because acquiring such annotations remains costly, selecting effective preference pairs under a limited query budget is a critical yet underexplored problem in offline PbRL.

A static preference set should broadly cover the behaviors contained in the offline dataset, reducing reward extrapolation in poorly supervised regions. However, exhaustive coverage is generally infeasible under a limited budget. Moreover, repeatedly querying already well-supervised regions may yield diminishing returns, while performance deficiencies elsewhere remain unaddressed. This creates a potential mismatch between where preference supervision is concentrated and where it is most useful for improving the current policy \citep{hu2024query}. As policy optimization proceeds, the learned policy may also deviate from behavior distribution and favor actions that receive insufficient support, making their rewards unreliable \citep{fujimoto2019off,kumar2020conservative}. Preference querying should therefore account for both global dataset coverage and the needs of an evolving policy. Rather than treating annotation collection as a one-shot pre-processing stage, preference queries should be progressively adjusted according to policy learning. This motivates a closed-loop active learning formulation in which the current policy guides subsequent preference queries, while newly acquired supervision in turn improves reward learning and policy optimization.

Inspired by the informativeness--representativeness perspective in active learning \citep{huang2010active}, we propose \emph{Training-Aware Active Preference Querying} (APQ), which distributes a fixed annotation budget across multiple querying rounds interleaved with policy training. APQ characterizes representativeness through \emph{Preference Coverage} and introduces \emph{Behavior--Support Mismatch} as a policy-conditioned proxy for informativeness. Preference Coverage expands supervision across diverse behaviors in the offline dataset, whereas Behavior--Support Mismatch prioritizes regions where actions favored by the current policy lack sufficient support from the behavior data. Together, these criteria balance global coverage with policy-relevant supervision. As the set of low-support candidates evolves during training, APQ adaptively reallocates the queries budget to match changing supervision needs.

Our main contributions are summarized as follows:

\begin{itemize}
\item We systematically investigate how the construction of preference-pair datasets affects downstream policy learning, and demonstrate the importance of improving offline PbRL from a fundamental, data-centric perspective.
\item We propose \emph{Training-Aware Active Preference Querying} (APQ), an active preference selection framework that jointly considers \emph{Preference Coverage} and \emph{Behavior--Support Mismatch}, and adaptively reallocates the annotation budget to meet evolving supervision needs during policy training.
\item To the best of our knowledge, this work is the first to introduce an active learning formulation into offline PbRL, providing a new perspective in which preference querying and policy optimization are treated as a jointly evolving, closed-loop learning process.
\end{itemize}

\begin{figure*}[t]
    \centering
    \includegraphics[width=0.98\textwidth]
    {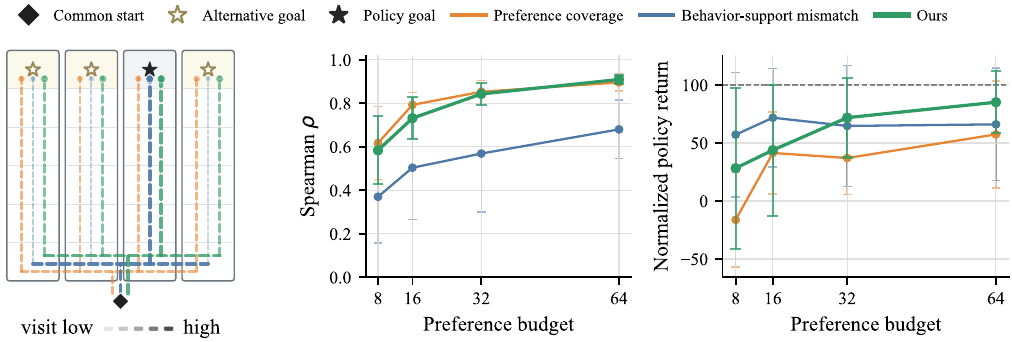}
    \caption{(a) State visitation represented by selected query segments at $B=64$. Darker traces indicate more frequent visitation;
    Preference Coverage(PC) covers diverse behavior modes, Behavior-Support Mismatch(BSM) focuses on the reference-policy
    route, and PC+BSM combines both patterns.
    (b) Spearman correlation between predicted and ground-truth cumulative
    returns on held-out segments.
    (c) Normalized downstream policy return, with the dashed line indicating
    $100$. Panels (b)--(c) report the mean $\pm$ standard deviation over ten
    seeds.
    }
    \label{fig:gridworld}
\end{figure*}

\section{Motivation: Preference Coverage and
Behavior-Support Mismatch}
\label{sec:motivation}

Active learning commonly balances representativeness and informativeness
\citep{huang2010active}. In offline PbRL, representativeness requires queried
preferences to cover the diverse behavior modes contained in the fixed offline
dataset, whereas informativeness should reflect the supervision needs of the
downstream policy. In particular, regions where the policy proposes weakly
supported actions may require more targeted preference feedback. We use a
controlled GridWorld experiment to examine whether preference coverage and behavioral support provide complementary
benefits for reward learning and downstream policy optimization.

\paragraph{GridWorld setting.}
As illustrated in Figure~\ref{fig:gridworld}(a), the environment contains a
common start state and four goal regions with different terminal returns. The
fixed offline dataset contains trajectories reaching every goal, but the route
toward the highest-return goal is sparsely represented, creating a controlled
behavior-support mismatch. We designate this goal as the reference-policy goal
and define a fixed goal-directed policy that moves toward it. This policy is
used only to identify policy-relevant states and actions and is neither learned
nor updated during the experiment. Candidate comparisons and held-out
evaluation segments are constructed from disjoint episodes of the fixed
dataset, and no additional environment interaction is used.

\paragraph{Preference query strategies.}
To control comparison difficulty, candidate segment pairs are partitioned
according to their ground-truth return gaps, and every strategy
receives the same query quota within each partition.
\emph{Preference Coverage (PC)} greedily selects comparisons that introduce
grid states underrepresented by previous queries, thereby expanding
supervision across the offline behavior space.
\emph{Behavior-Support Mismatch (BSM)} prioritizes states along the
reference-policy route where the actions proposed by the reference policy have
low empirical support in the offline dataset.
\emph{PC+BSM (Ours)} considers both criteria within each return-gap partition.
The selected comparisons are labeled and used to train the same preference
reward model before downstream policy optimization.

\paragraph{Results.}
Figure~\ref{fig:gridworld}(a) shows that PC distributes preference supervision
across the behavior modes in the offline dataset, whereas BSM concentrates
queries along the reference-policy route, where the actions proposed by the
reference policy have low behavioral support. Accordingly, PC achieves a
higher Spearman correlation than BSM on held-out segments
(Figure~\ref{fig:gridworld}(b)), indicating that broad coverage improves the
global reward-ranking reliability of the learned reward model. In contrast,
BSM obtains a higher mean normalized policy return than PC across the evaluated
budgets (Figure~\ref{fig:gridworld}(c)). Thus, preference queries that improve
reward reliability over the entire offline dataset are not necessarily the
most useful for downstream policy optimization; targeted supervision of
policy-relevant low-support regions can provide greater policy utility despite
lower global ranking accuracy.

PC+BSM considers both requirements. At the largest budget, it preserves the
strong reward-ranking performance associated with PC while achieving the
highest mean policy return. The controlled study therefore shows that
dataset-wide behavior coverage and policy-conditioned behavioral support
address distinct preference-acquisition needs. These observations motivate
APQ, which takes both aspects into account when selecting preferences
throughout the closed-loop offline training process.

\section{Methodology}
\label{sec:method}

We consider offline PbRL over an unlabeled offline dataset
$\mathcal{D}=\{\tau_i\}_{i=1}^{N}$, where each segment is given by $\tau_i=\{(s_j^{i},a_j^{i})\}_{j=0}^{T}.$ A long episode determined by terminal or timeout signal is denoted by $e$. And a candidate preference comparison is denoted by $q=(\tau^1,\tau^2)$. The cumulative preference set $\mathcal{D}_{\mathrm{pref}}$ consists of
labeled comparisons $(\tau^1,\tau^2,o^t)$. At acquisition round $t$, $\pi_t$ denotes the current policy and $B_t$ the round-wise annotation budget. We use $\pi_t(s)$ to denote the deterministic mean action of the current policy at state $s$.

Motivated by the informativeness--representativeness perspective of active
learning \citep{huang2010active}, we present Training-Aware Active Preference
Querying (APQ). As illustrated in Figure~\ref{fig:overview}, APQ instantiates these two principles in offline preference acquisition through preference coverage and behavior-support mismatch,
respectively. Preference coverage promotes representative supervision over the fixed offline behavior distribution, whereas behavior-support mismatch
identifies low-support regions that are informative to the current policy.

\begin{figure}[t]
    \centering
    \includegraphics[width=\columnwidth]
    {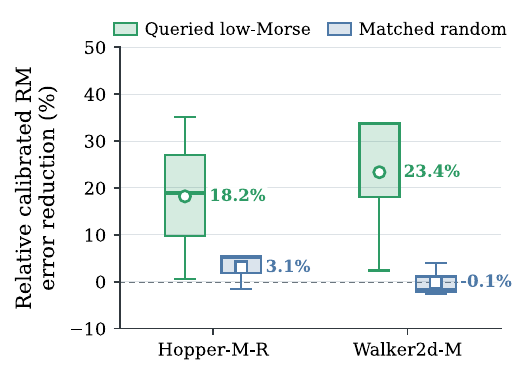}
    \caption{
    Reward-model error reduction after BSM acquisition.
    We report the relative reduction in calibrated segment-level reward-model
    error on queried low-Morse segments and equally sized matched random
    controls. Positive values indicate reduced error after reward-model
    training. Boxes show the interquartile range, horizontal lines denote the
    median, whiskers indicate the minimum and maximum.
    }
    \label{fig:bsm_reward_error}
\end{figure}

\subsection{Preference Coverage Querying}
\label{sec:preference_coverage}
Sparse preference annotations often cover only a small subset of offline
behaviors, limiting reward-model generalization across the dataset. We
therefore introduce preference coverage (PC) as a query-space proxy for
representativeness, with the goal of expanding supervision toward
state-sequence patterns that remain underrepresented by current preference set.

Let $\mathcal{U}_t$ denote candidate segment pool at acquisition round $t$. Each candidate comparison is represented by concatenating the normalized state
sequences of its two segments. Previously queried comparisons are treated as
existing centers. For every candidate, PC computes its Euclidean
distance to the nearest center and selects the candidate with the largest such
distance.

\begin{equation}
q^\star =
\arg\max_{q \in \mathcal{U}_t}
\;\min\limits_{q' \in \mathcal{D}_{\mathrm{pref}}}
\left\lVert \phi(q) - \phi(q') \right\rVert_2.
\label{eq:preference_coverage}
\end{equation}
where $\phi(q)$ denotes the flattened concatenation of the normalized state
sequences from the two segments in comparison $q$.
The selected comparison is then added as a new center, after which
the nearest-center distances of all remaining candidates are updated. This
greedy procedure is repeated until the PC budget is filled,
progressively expanding supervision toward behavior patterns that are poorly
represented by the accumulated queries. When no center is available, PC initializes the center set with a uniformly sampled candidate. Overall, PC progressively broadens the behavioral coverage of the accumulated
preference set, providing representativeness supervision for reward-model generalization.

\subsection{Behavior-Support Mismatch Querying}
\label{sec:behavior_support_mismatch}
Offline policy optimization is vulnerable to extrapolation error when the
learned policy selects actions outside the support of the offline behavior
distribution. In offline PbRL, sparse preference supervision may leave reward estimates
poorly constrained in regions outside the offline behavior support, making
such regions spuriously attractive during policy optimization. Consequently,
the learned policy may deviate from the support of the behavior distribution. We therefore use behavior-support mismatch (BSM) to identify
policy-relevant low-support regions that require additional preference
supervision. As shown in Figure~\ref{fig:bsm_reward_error}, after reward update, prediction error decreases
substantially more on the segments selected by BSM than on matched
random segments, indicating that BSM helps correct reward estimates in weakly supported regions.

To estimate this mismatch, we adapt the Morse neural network
\citep{dherin2023morse,srinivasan2024offline} to measure conditional
state--action support. Given a normalized state $\bar{s}$ and an action $a$,
the network maps their concatenation to an action-dimensional representation
and evaluates its proximity to $a$ using an RBF Morse kernel:
\begin{equation}
m_\psi(s,a)
=
\exp\!\left[
-\tfrac{1}{2}\lambda^2
\left\|f_\psi([\bar{s};a])-a\right\|_2^2
\right].
\label{eq:morse_score}
\end{equation}
Here, $f_\psi$ has an action-dimensional output and $\lambda=5$ in all
experiments. The score satisfies $m_\psi(s,a)\in[0,1]$. A high value indicates
that $(s,a)$ lies close to a mode of the offline state--action distribution,
whereas a low value indicates low behavioral support. Accordingly,
$1-m_\psi(s,a)$ can be interpreted as epistemic uncertainty, and APQ
prioritizes regions in which current-policy actions receive low Morse scores.

Morse is pretrained only on $\mathcal{D}$. For each observed state--action
pair, alternative actions are sampled uniformly at the same state, and the
network is optimized using
\begin{equation}
\begin{aligned}
\mathcal{L}(\psi)
=
\mathbb{E}_{(s,a)\sim\mathcal{D}}
\Big[
&-\log m_\psi(s,a) \\
&+
\mathbb{E}_{\widetilde a\sim\mathcal{U}(\mathcal{A})}
m_\psi(s,\widetilde a)
\Big].
\end{aligned}
\label{eq:morse_loss}
\end{equation}
Here, $\mathcal{U}(\mathcal{A})$ denotes the uniform distribution over the
action space. After pretraining, the Morse
parameters are frozen. We denote the low-support threshold by $\delta$ and
set it to one standard deviation below the mean Morse score of observed
state--action pairs in $\mathcal{D}$.

At each policy-dependent round, BSM evaluates the current policy action
$\pi_t(s)$ at every offline state. To prioritize complete behavior regions
rather than isolated transitions, it aggregates support at the episode level.
For an episode $e$, viewed as its sequence of states, its mean support is
\begin{equation}
\overline{m}_\psi(e)
=
\frac{1}{|e|}
\sum_{s\in e}
m_\psi\!\left(s,\pi_t(s)\right).
\label{eq:episode_support}
\end{equation}
$\overline{m}_\psi$ is recomputed using the current policy at every acquisition
round. At round $t$, episodes that satisfy $\overline{m}_\psi < \delta$ are
ranked in increasing order of support. Let $N_t^{\mathrm{S}}$ denote the number of low-support candidate episodes
identified under the current policy. A larger value indicates that the policy
proposes weakly supported actions in more offline episodes.

Within each selected episode, BSM scans consecutive non-overlapping
length-$H$ segments and selects the first segment whose mean policy-action
support falls below $\delta$. To complete the comparison, it samples a
length-$H$ reference segment from the nearest distinct previously queried
episode, measured by the Euclidean distance between mean normalized states;
when no query history is available, the reference episode is sampled uniformly
from the valid offline episodes.

\subsection{Adaptive Query Reallocation}
\label{sec:adaptive_reallocation}
Preference acquisition in offline PbRL is often performed as a separate
preprocessing stage, where the query set is fixed before reward learning and
policy optimization. However, such a fixed query set cannot account for the
changing information requirements during training: reward updates alter the
policy, and policy updates reveal new regions where additional preference
supervision is required.
Therefore, a fixed
allocation between PC and BSM queries may fail to reflect the evolving
acquisition needs of the current policy. APQ adapts the composition
according to the change in low-support candidate episodes, assigning more
budget to BSM queries when policy-relevant mismatches increase and relying
more on PC queries otherwise.

We denote $\rho_t$ as the fraction of the round-wise budget assigned to
behavior-support-mismatch queries. The first acquisition round with an
available policy-dependent signal initializes $\rho_t=0.5$. In subsequent
rounds, APQ adapts $\rho_t$ according to the relative change in the number of
low-support candidate episodes between two consecutive acquisition rounds. When the relative change is within 0.1, APQ retains the previous allocation. Otherwise, the fraction is adjusted according to candidate change:
\begin{equation}
\Delta \rho
=
\frac{N_t^{\mathrm{S}}-N_{t-1}^{\mathrm{S}}}
     {N_{t-1}^{\mathrm{S}}}
\label{eq:morse_relative_change}
\end{equation}
When $N_{t-1}^{\mathrm{S}}=0$, $\rho_t$ is set to 1 if any low-support
candidate appears in the current round and to zero otherwise. An increase in low-support candidates raises the BSM-query proportion as $0.5+\Delta \rho$, whereas a decrease restores initial fraction. The proportion is capped at 0.8 to avoid allocating the entire
budget to a single component. If the available low-support candidates are
insufficient, the remaining query budget is assigned to PC queries. Adaptive Query Reallocation makes the annotation budget responsive to training
dynamics, thereby improving the efficiency and marginal utility of preference
acquisition.

\subsection{Closed-Loop Training}
\label{sec:closed_loop}

APQ introduces a training-aware acquisition process, where query
selection is conditioned on the intermediate training state rather than
determined only from the initial offline dataset. At each acquisition round,
APQ selects preference queries from the fixed offline dataset and obtains their
preference labels. The newly labeled comparisons are accumulated with
previous preferences to update the reward model, whose predictions are then
used to relabel the complete offline dataset. The relabeled dataset is
subsequently used for policy optimization, producing an updated policy that
guides the next acquisition round.

Through this iterative interaction among preference querying, preference
labeling, reward learning, dataset relabeling, and policy optimization, APQ
forms closed-loop active learning process. The updated policy changes the
policy-dependent BSM scores and can expose new low-support regions for future
queries. Meanwhile, accumulated preference supervision updates the center set
used by PC, allowing subsequent coverage queries to complement historical
annotations and the BSM queries selected under the current training state. APQ
therefore continuously adapts preference acquisition to both the evolving
learner and the accumulated supervision.

\begin{table*}[!t]
\centering
\small
\begin{tabular*}{\textwidth}{
@{\extracolsep{\fill}}lcccccc@{}
}
\toprule
Dataset & OPRL & PT & PT+PDS & IDRL & OPRIDE & APQ (Ours) \\
\midrule
halfcheetah-medium-v2
& $41.9\pm0.1$ & $42.1\pm0.1$ & $41.5\pm0.1$
& $40.1\pm0.2$ & $42.4\pm0.1$
& $\mathbf{45.5\pm0.2}$ \\
hopper-medium-v2
& $23.0\pm0.1$ & $36.9\pm2.1$ & $35.8\pm1.8$
& $42.9\pm8.2$ & $38.5\pm2.2$
& $\mathbf{50.0\pm2.9}$ \\
walker2d-medium-v2
& $70.6\pm1.1$ & $71.7\pm2.6$ & $70.9\pm1.8$
& $76.0\pm4.0$ & $72.7\pm1.8$
& $\mathbf{79.8\pm0.6}$ \\
halfcheetah-medium-replay-v2
& $40.3\pm0.3$ & $\mathbf{44.4\pm0.5}$ & $2.6\pm0.0$
& $43.2\pm0.7$ & $38.2\pm1.8$
& $41.1\pm0.5$ \\
hopper-medium-replay-v2
& $78.7\pm3.2$ & $84.5\pm4.1$ & $3.0\pm0.0$
& $70.9\pm5.2$ & $0.7\pm0.0$
& $\mathbf{91.2\pm3.6}$ \\
walker2d-medium-replay-v2
& $47.3\pm13.2$ & $\mathbf{71.3\pm8.3}$ & $1.4\pm0.1$
& $50.5\pm4.9$ & $12.6\pm3.0$
& $69.6\pm1.2$ \\
halfcheetah-medium-expert-v2
& $81.8\pm0.6$ & $81.9\pm0.1$ & $82.4\pm0.2$
& $89.4\pm2.2$ & $86.5\pm1.5$
& $\mathbf{90.6\pm1.9}$ \\
hopper-medium-expert-v2
& $67.7\pm3.7$ & $68.0\pm2.6$ & $69.1\pm1.7$
& $83.4\pm5.1$ & $82.3\pm5.8$
& $\mathbf{108.7\pm2.5}$ \\
walker2d-medium-expert-v2
& $108.3\pm3.8$ & $109.4\pm0.3$ & $108.4\pm0.5$
& $109.7\pm0.6$ & $\mathbf{110.3\pm0.2}$
& $109.5\pm1.5$ \\
\midrule
\textbf{Average}
& $62.18$ & $67.80$ & $46.12$
& $67.34$ & $53.80$ & $\mathbf{76.22}$ \\
\bottomrule
\end{tabular*}
\caption{Normalized D4RL scores over the final 10 evaluations.
All results are reported as the mean and standard deviation over five
random seeds. Bold entries denote the best mean score in each row.}
\label{tab:d4rl_main}
\end{table*}

\begin{table*}[!t]
\centering
\small
\begin{tabular*}{\textwidth}{
@{\extracolsep{\fill}}lcccccc@{}
}
\toprule
Task & OPRL & PT & PT+PDS & IDRL & OPRIDE & APQ (Ours) \\
\midrule
lever-pull-v2
& $\mathbf{40.3\pm2.4}$ & $23.6\pm8.1$ & $15.2\pm0.6$
& $33.1\pm1.2$ & $31.0\pm0.6$ & $27.8\pm4.4$ \\
peg-insert-side-v2
& $3.5\pm1.8$ & $92.4\pm4.2$ & $93.1\pm4.3$
& $67.4\pm0.1$ & $90.9\pm2.0$
& $\mathbf{98.4\pm0.8}$ \\
plate-slide-v2
& $77.4\pm1.6$ & $\mathbf{97.0\pm2.5}$ & $75.8\pm11.9$
& $79.6\pm3.5$ & $93.6\pm5.5$ & $92.5\pm2.4$ \\
push-v2
& $10.6\pm1.5$ & $20.3\pm4.1$ & $97.7\pm3.5$
& $30.7\pm5.3$ & $78.2\pm3.4$
& $\mathbf{98.7\pm0.2}$ \\
push-back-v2
& $0.8\pm0.0$ & $\mathbf{120.5\pm1.9}$ & $7.4\pm0.5$
& $14.0\pm1.1$ & $2.5\pm0.1$
& $90.2\pm12.0$ \\
push-wall-v2
& $7.4\pm4.2$ & $23.4\pm5.0$ & $10.6\pm0.3$
& $6.4\pm0.0$ & $8.0\pm0.1$
& $\mathbf{96.8\pm1.4}$ \\
reach-v2
& $63.5\pm2.9$ & $94.7\pm5.5$ & $82.3\pm25.5$
& $75.8\pm1.8$ & $98.5\pm0.1$
& $\mathbf{99.1\pm0.1}$ \\
soccer-v2
& $34.3\pm4.0$ & $22.6\pm2.2$ & $41.5\pm1.9$
& $34.3\pm2.1$ & $38.4\pm5.1$
& $\mathbf{65.9\pm3.7}$ \\
sweep-into-v2
& $37.1\pm13.9$ & $\mathbf{81.0\pm0.4}$ & $26.0\pm4.7$
& $63.1\pm3.5$ & $42.4\pm10.6$
& $51.5\pm10.8$ \\
sweep-v2
& $6.8\pm1.8$ & $98.7\pm1.1$ & $98.0\pm0.2$
& $73.0\pm2.8$ & $100.3\pm0.2$
& $\mathbf{100.6\pm0.3}$ \\
\midrule
\textbf{Average}
& $28.17$ & $67.42$ & $54.76$
& $47.74$ & $58.38$ & $\mathbf{82.15}$ \\
\bottomrule
\end{tabular*}
\caption{Normalized return on Meta-World over the final 10 evaluations.
All results are reported as the mean and standard deviation over five
random seeds. Bold entries denote the best mean score in each row.}
\label{tab:metaworld_main}
\end{table*}

\begin{figure*}[!t]
    \centering
    \includegraphics[width=0.98\textwidth]{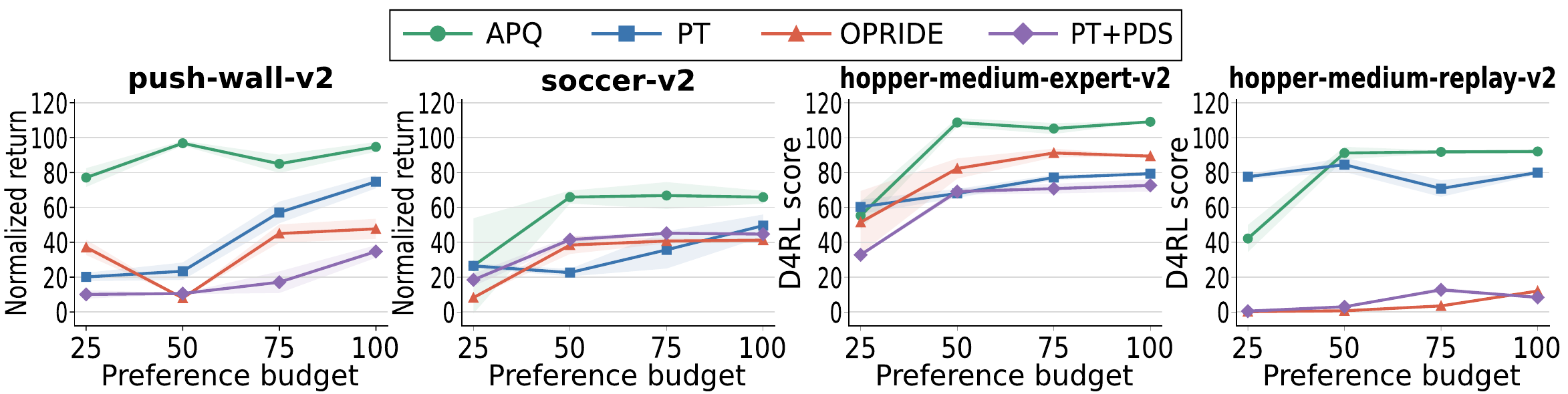}
    \caption{
    Performance across various query budgets.
    Performance of APQ and representative baselines under
    $B\in\{25,50,75,100\}$. Meta-World panels report
    normalized return, whereas D4RL panels report normalized score.
    }
    \label{fig:query_efficiency}
\end{figure*}

\section{Experiments}
\label{sec:experiments}

\subsection{Experimental Setup}

We evaluate APQ on D4RL locomotion datasets
\citep{fu2020d4rl} and Meta-World manipulation tasks
\citep{yu2020meta}. For Meta-World, we construct fixed offline datasets by
perturbing task-specific scripted policies to obtain mixtures of medium- and
expert-quality behavior. All methods use the same offline transitions, without
additional environment interaction during training. We report the standard
D4RL normalized score. Meta-World returns are normalized using the mean returns
of the bottom and top $5\%$ offline trajectories as the $0$ and $100$
reference points, respectively, without clipping. Results are reported as the
mean and standard deviation over five random seeds, with each evaluation
averaged over ten episodes.

We compare APQ with OPRL \citep{shin2023benchmarks}, Preference Transformer
(PT) \citep{kim2023preference}, PT+PDS \citep{hu2023provable}, IDRL
\citep{lindner2021information}, and OPRIDE \citep{yang2026opride}. We use the
disagreement-based variant of OPRL, which performs best in our implementation.
Preference labels are generated by a simulated oracle that compares the
ground-truth cumulative returns of queried segments. All methods use PT as the
reward learner and IQL \citep{kostrikov2021offline} as the policy learner, and
share the same datasets, oracle, segment length, reward processing, evaluation
protocol, and total numbers of reward-model and policy-optimization updates.
In our controlled comparison, all baselines complete preference acquisition
before policy optimization. APQ instead partitions the query budget across
multiple acquisition rounds and interleaves querying with reward-model updates,
full-dataset relabeling, and policy training. Further implementation details
are provided in the Appendix.

\begin{table*}[!t]
\centering
\footnotesize
\begin{tabular*}{\textwidth}{
@{\extracolsep{\fill}}
lcccccc
@{}
}
\toprule
Environment
& Random
& BSM Only
& PC Only
& Fixed $1{:}1$
& Frozen Policy
& APQ \\
\midrule
\multicolumn{7}{l}{\textit{D4RL normalized score}} \\
\midrule
hopper-medium-v2
& $39.0\pm8.0$
& $43.1\pm1.5$
& $36.8\pm6.2$
& $32.6\pm13.5$
& $30.7\pm7.2$
& $\mathbf{50.0\pm2.9}$ \\
hopper-medium-replay-v2
& $83.7\pm5.7$
& $82.6\pm8.7$
& $84.8\pm7.4$
& $83.9\pm4.6$
& $81.4\pm3.1$
& $\mathbf{91.2\pm3.6}$ \\
walker2d-medium-expert-v2
& $101.4\pm0.3$
& $105.4\pm7.0$
& $93.9\pm10.0$
& $100.0\pm8.9$
& $101.9\pm1.1$
& $\mathbf{109.5\pm1.5}$ \\
\midrule
\multicolumn{7}{l}{\textit{Meta-World normalized return}} \\
\midrule
lever-pull-v2
& $22.0\pm7.1$
& $19.8\pm7.3$
& $26.5\pm7.8$
& $24.1\pm4.6$
& $21.3\pm1.4$
& $\mathbf{27.8\pm4.4}$ \\
peg-insert-side-v2
& $69.7\pm47.1$
& $91.5\pm6.0$
& $91.9\pm7.3$
& $89.5\pm7.3$
& $92.9\pm7.1$
& $\mathbf{98.4\pm0.8}$ \\
push-back-v2
& $76.4\pm28.7$
& $59.5\pm2.0$
& $77.3\pm4.7$
& $63.5\pm7.2$
& $80.1\pm8.6$
& $\mathbf{90.2\pm12.0}$ \\
push-wall-v2
& $79.9\pm34.9$
& $65.1\pm46.2$
& $60.5\pm40.7$
& $29.7\pm41.2$
& $37.9\pm34.8$
& $\mathbf{96.8\pm1.4}$ \\
soccer-v2
& $29.8\pm11.9$
& $41.2\pm9.3$
& $23.3\pm4.8$
& $65.6\pm15.6$
& $44.7\pm1.3$
& $\mathbf{65.9\pm3.7}$ \\
sweep-into-v2
& $40.8\pm10.2$
& $31.9\pm11.8$
& $9.6\pm3.7$
& $39.5\pm9.6$
& $39.3\pm1.9$
& $\mathbf{51.5\pm10.8}$ \\
\bottomrule
\end{tabular*}

\caption{
Controlled ablations of APQ over five random seeds.
All variants share the same PC initialization. BSM Only and PC Only retain one
acquisition component, Fixed $1{:}1$ removes adaptive reallocation, and Frozen
Policy removes feedback from subsequent policy updates. Bold entries denote
the highest mean in each row.
}
\label{tab:query_ablation}
\end{table*}

\subsection{Main Results}
\label{sec:main_results}
\paragraph{Overall Performance}
Tables~\ref{tab:d4rl_main} and~\ref{tab:metaworld_main} report the main results.
On D4RL, APQ improves the strongest controlled baseline, PT, from $67.80$ to
$76.22$ in average normalized score and achieves the highest mean on six of
the nine datasets. On Meta-World, APQ improves the strongest-baseline average
from $67.42$ to $82.15$ and achieves the highest mean on six of the ten tasks.
Although APQ is not uniformly best on every task, it achieves the strongest
aggregate performance in both domains.
These gains can be attributed to the training-aware design of APQ. Rather than
fixing all queries before optimization, APQ uses the current policy to
reassess where its selected actions are weakly supported by the offline
behavior and combines this signal with the preference coverage accumulated
across previous rounds. The effect of this policy coupling is examined
directly through the Frozen Policy ablation below. We additionally report a
survival-instinct experiment \citep{li2023survival} in the Appendix, which
assesses how much task-directed behavior persists under uninformative or
misleading rewards and helps distinguish dataset-induced behavioral priors
from improvements that require learned preference rewards.

\paragraph{Query Efficiency.}
To assess query efficiency of APQ, we
conduct budget-sensitivity experiments on two D4RL datasets and two
Meta-World tasks. Figure~\ref{fig:query_efficiency} compares APQ with PT,
OPRIDE, and PT+PDS across preference-query budgets. Under the smallest budget, APQ achieves the highest mean on Push-Wall and remains comparable to PT on Soccer. At every larger budget
shown, APQ achieves the highest mean on all four tasks. This pattern is
consistent with APQ's multi-round design: initial queries establish broad
preference supervision, while subsequent rounds use intermediate reward-model
and policy updates to guide acquisition. Overall, APQ provides a favorable
trade-off between annotation budget and downstream policy performance across
both evaluation domains.

\subsection{Ablation Study}
\label{sec:query_ablation}
We progressively remove the main design choices of APQ. All variants share the
same PC initialization, query budget, reward and policy learners, optimization
schedule, random seeds, and evaluation protocol. PC Only retains only
preference-coverage querying after initialization, whereas BSM Only retains
only behavior-support-mismatch querying. Fixed $1{:}1$ uses both components
with a constant balanced allocation. Frozen Policy preserves the multi-round
schedule and adaptive allocation but uses the policy obtained in the first
policy-dependent round for all later BSM evaluations. Random samples all
subsequent queries uniformly.

Table~\ref{tab:query_ablation} shows that APQ achieves the highest mean on all
nine evaluated tasks. Its consistently higher mean than PC Only and BSM Only
supports the complementary roles of the two components: PC expands supervision
toward underrepresented offline behavior patterns, whereas BSM targets regions
associated with weakly supported actions of the current policy.
APQ also achieves a higher mean than Fixed $1{:}1$ on every evaluated task,
supporting adaptive reallocation in response to changes in low-support
candidate availability. Its higher mean than Frozen Policy on all nine tasks
provides more direct evidence for training-aware policy coupling, since Frozen
Policy preserves the acquisition schedule and allocation rule while preventing
later policy updates from changing the BSM signal. Together, these comparisons
show that APQ benefits from complementary query objectives, adaptive query
composition, and feedback from the evolving downstream policy.

\section{Related Work}
\label{sec:related_work}

\paragraph{Preference-based reinforcement learning.}
Preference-based reinforcement learning (PbRL) learns reward functions from
pairwise comparisons over behavior segments
\citep{christiano2017deep}. Prior methods improve feedback efficiency through
unsupervised pretraining, semi-supervised reward learning, and data
augmentation \citep{lee2021pebble,park2022surf}, while Preference Transformer
models history-dependent rewards from trajectory sequences
\citep{kim2023preference}. Offline PbRL restricts preference acquisition and
policy optimization to behavior contained in a fixed dataset, avoiding
additional training-time interaction while increasing the importance of
allocating limited preference feedback
\citep{shin2021offline,shin2023benchmarks}. APQ builds on established reward
and policy learners and focuses on integrating preference acquisition with
downstream policy training.

\paragraph{Preference-query acquisition.}
Existing methods commonly prioritize comparisons using reward-model
disagreement, predictive uncertainty, or information gain
\citep{sadigh2017active,lee2021pebble,lindner2021information,
shin2023benchmarks}. B-Pref additionally evaluates coverage-based sampling
over behavior-segment representations \citep{lee2021b}. Because
reward-model-centered criteria need not reflect the requirements of policy
optimization, they may produce query--policy misalignment
\citep{hu2024query}. OPRIDE addresses this issue by selecting comparisons
according to uncertainty in value differences \citep{yang2026opride}.
However, its acquisition process does not use the continually updated
downstream policy to redefine behavioral-support queries in subsequent
rounds. Preference coverage presents a complementary concern because
uncertainty-oriented acquisition may concentrate annotations on a narrow
subset of behaviors. PPE improves preference-buffer coverage by collecting
additional policy-proximal trajectories \citep{zhu2026improving}. This
expansion relies on additional environment interaction, whereas APQ constructs
every query exclusively from the original fixed offline dataset. APQ therefore
coordinates preference coverage queries over existing offline segment comparisons
with behavior support queries conditioned on the evolving
downstream policy, while explicitly feeding policy updates back into
subsequent acquisition rounds.

\section{Conclusion}
\label{sec:conclusion}

This paper analyses how preference-pair construction in offline PbRL
affects policy learning. To address the limitation that static
preference sets cannot adapt to the evolving supervision needs of the learned
policy, we introduce APQ. APQ jointly
considers Preference Coverage and Behavior--Support Mismatch and dynamically
reallocates a fixed annotation budget across acquisition rounds. Experiments
on D4RL, and Meta-World demonstrate strong query efficiency and policy performance. To the best of our knowledge, APQ is the first active learning framework for offline PbRL, providing a
new perspective on future research.

\section{Acknowledgments}
This work was supported by the NSFC (U2441285).

\bibliography{aaai2027}

% Check whether the conference requires a reproducibility checklist to be included in the paper.
% If so, you can uncomment the following line and ajust the path to include it.
% \input{ReproducibilityChecklist.tex}

\end{document}